\documentclass[letterpaper]{article} 
\usepackage{aaai2027}  
\usepackage[hyphens]{url}  
\usepackage{graphicx} 
\usepackage{natbib}  
\usepackage{caption} 
\usepackage{amsfonts}
\usepackage{algorithm}
\usepackage{algorithmic}
\usepackage{booktabs}
\usepackage{amssymb}

\usepackage{newfloat}
\usepackage{listings}
\usepackage{amsmath}
\DeclareCaptionStyle{ruled}{labelfont=normalfont,labelsep=colon,strut=off} 
\floatstyle{ruled}
\newfloat{listing}{tb}{lst}{}
\floatname{listing}{Listing}

\usepackage{xcolor}
\usepackage[table]{xcolor}
\definecolor{instructionred}{RGB}{196,99,106}
\definecolor{scenegreen}{RGB}{123,177,91}

\usepackage{booktabs}

\title{Beyond Instruction or Scene: Complementary Guidance for \\ Training-Free Visual Token Selection in 3D MLLMs}
\author{
    Yuhui Lin\textsuperscript{\rm 1,2},
    Siyue Yu\textsuperscript{\rm 1}\corresponding,
    Guangliang Cheng\textsuperscript{\rm 2},
    Jimin Xiao\textsuperscript{\rm 1}\corresponding
}
\affiliations{
    \textsuperscript{\rm 1}Xi'an Jiaotong-Liverpool University
    \quad \textsuperscript{\rm 2}University of Liverpool\\
    yuhui.lin21@student.xjtlu.edu.cn, siyue.yu02@xjtlu.edu.cn,\\
    guangliang.cheng@liverpool.ac.uk, jimin.xiao@xjtlu.edu.cn
}

\begin{document}

\maketitle

\begin{abstract}
Scene-level 3D multimodal large language models (3D MLLMs) provide strong scene understanding and spatial reasoning capabilities, but their inference efficiency is limited by the large number of object-level visual tokens in complex 3D scenes. Existing training-free visual token pruning methods typically rely on either instruction semantics or scene structure, which may discard essential structural context or task-relevant objects, respectively. To address this issue, we propose Complementary Selector (CoSelector), a training-free instruction and scene joint guidance strategy for efficient visual token selection in scene-level 3D MLLMs. CoSelector jointly models instruction-to-visual semantic similarity and inter-visual structural similarity to measure task relevance and structural importance, respectively. CoSelector progressively selects a compact subset of object-level visual tokens through greedy search and dynamically balances the marginal gains from instruction semantics and scene structure according to their discriminability and magnitude. Consequently, CoSelector preserves instruction-relevant targets together with background context, spatial references, and relational cues while substantially reducing LLM inference overhead. Extensive experiments on five 3D vision-language benchmarks demonstrate that CoSelector consistently outperforms existing training-free visual token pruning methods, even at a 90\% pruning ratio. The code is available at \url{https://github.com/sol924/Co-selector}.
\end{abstract}

\section{Introduction}

3D Multimodal Large Language Models~\cite{huang2024chat, huang2026chat} integrate 3D scene representations with LLMs to support comprehensive scene understanding, spatial reasoning, and embodied interaction. In this way, 3D MLLMs provide an important foundation for the development of next generation models for spatial and embodied intelligence~\citep{yu2026deepresearchdeepresearch}.
However, the practical deployment of 3D MLLMs is still constrained by high computational cost~\citep{jin2023kernel}. This is because a 3D scene typically contains complex object distributions, geometric layouts, and spatial dependencies. To adequately capture such fine-grained semantic and spatial information, 3D encoders often generate a large number of high-dimensional visual tokens, which are subsequently fed into LLMs. Processing these visual tokens substantially increases attention computation, memory consumption, and inference latency. 

To alleviate this computational burden, 3D visual token pruning~\cite{huang2025fast3d,lin2026efficient3d} has emerged as a promising strategy for efficient inference in 3D MLLMs. It aims to remove redundant or less informative visual tokens while preserving the critical semantic and spatial information required for scene understanding and reasoning.
However, as illustrated in Fig.~1(a), existing 3D methods~\cite{huang2025fast3d,lin2026efficient3d} typically rely on an auxiliary visual token-importance predictor that must be trained separately to identify redundant visual tokens. This additional training introduces extra computational and optimization costs and often requires method-specific adaptation when applied to different 3D MLLMs. This naturally raises an important question: \textit{can effective 3D visual token pruning be achieved without introducing auxiliary trainable modules or additional optimization procedures?}

\begin{figure*}[t]
    \centering
    \includegraphics[width=\linewidth]{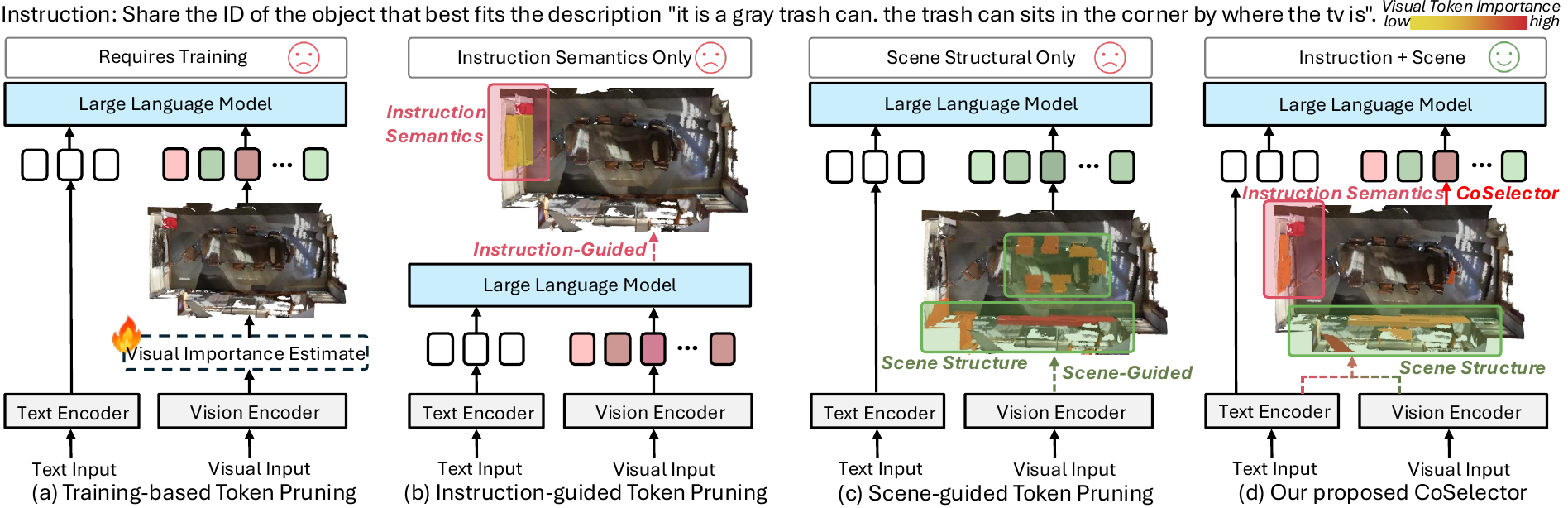}
    \caption{Comparison of visual token pruning strategies for 3D MLLMs. (a) Training-based methods require an extra visual importance estimator. (b) Instruction-guided methods retain instruction-relevant objects but may miss scene context. (c) Scene-guided methods preserve structural information but may overlook instruction-relevant objects. (d) CoSelector adaptively balances instruction semantics and scene structure to preserve task-relevant objects and essential scene context.}
    \label{fig:intro_upload}
\end{figure*}

In recent years, training-free visual token pruning has gained increasing attention in 2D MLLMs~\citep{jin2025feature,zhu2026vip}. Existing methods can be broadly categorized into instruction-guided~\cite{zhang2024sparsevlm, chen2025image} and scene-guided approaches ~\cite{shang2024llava,alvar2025divprune}, depending on whether token importance is estimated from instruction relevance or intra-visual relationships. Their success in 2D MLLMs motivates us to examine whether these paradigms can be effectively transferred to 3D MLLMs.

First, instruction-guided methods~\cite{chen2025image} assess visual token importance through semantic relevance to the input instruction, thereby prioritizing visual tokens associated with task-relevant objects, semantics, and attributes. However, when transferred to 3D scenes, instruction-guided methods may overlook contextual objects, spatial references, and inter-object relations that are weakly aligned with the instruction but critical to scene structure. For example, as shown in Fig.~1(b), instruction-guided pruning retains the target object related to the trash can but removes contextual objects serving as spatial references, making it difficult to resolve the spatial relation in the instruction.

Second, scene-guided methods retain representative visual tokens based on intra-visual relationships, such as visual diversity~\cite{alvar2025divprune}, or clustering structure~\cite{shang2024llava}. Although these methods can preserve representative scene content and reduce visual redundancy, the absence of explicit instruction guidance may cause task-relevant tokens to be discarded. For example, as shown in Fig.~1(c), scene-guided pruning preserves representative objects and the overall scene structure but may discard the gray trash can due to its high similarity to other objects, thereby losing the target object specified by the instruction.

Therefore, relying solely on either instruction-guided or scene-guided cues may be insufficient to preserve all the information required for 3D scene understanding and spatial reasoning. This challenge is further complicated by the fact that different 3D vision-language samples exhibit different token-preservation requirements. For object localization, attribute recognition, and object-centric question answering, the instruction often explicitly specifies the target objects or attributes. In such cases, tokens with high instruction relevance should be preferentially retained~\cite{zhang2024sparsevlm}~\citep{jin2026talent}. In contrast, spatial relation reasoning, scene-layout understanding, and reference-based question answering often depend on contextually important objects that are not explicitly mentioned in the instruction but serve as spatial anchors, contextual references, or relational bridges. These tasks therefore require greater attention to tokens with high scene-structure importance~\cite{tang2026video}. Accordingly, 3D visual token pruning should move beyond fixed importance criteria and adaptively balance instruction relevance and scene-structure importance.

Based on the above analysis, we propose a \textbf{Co}mplementary \textbf{Selector} (\textbf{CoSelector}) that jointly leverages instruction semantics and scene structure for visual token pruning in efficient scene-level 3D MLLM inference. As illustrated in Fig.~1(d), CoSelector reduces redundant object-level visual tokens while jointly preserving instruction semantics and scene structure. Specifically, our CoSelector computes instruction-object semantic similarity and object-object structural similarity to measure task relevance and structural importance, respectively.  Then, it performs adaptive greedy search to dynamically balance instruction semantics and scene structure according to the discriminability and overall magnitude of the corresponding instruction semantic and scene structural marginal gains. In this way, CoSelector preserves task-relevant targets together with background context, spatial references, and relational cues, producing a compact object subset that reduces the computational overhead of 3D MLLM inference while maintaining scene understanding and spatial reasoning capabilities.

In conclusion, our main contributions are as follows:

\begin{itemize}
    \item We reveal that instruction semantics and scene structure provide complementary guidance for 3D visual token pruning. Instruction semantics identifies task-relevant objects, whereas scene structure preserves spatial references, contextual objects, and inter-object relations.  Thus,
we aim to reduce redundant 3D visual tokens while preserving instruction semantic and scene structural information for 3D scene understanding.

    \item We introduce a \textbf{Co}mplementary \textbf{Selector} (\textbf{CoSelector}), an efficient greedy search algorithm that jointly considers instruction-object semantic similarity and object-object structural similarity to preserve task-relevant semantics, background context, and key spatial relations.

    \item Experiments on 3D vision-language benchmarks show that CoSelector performs competitively with fewer visual tokens. Specifically, CoSelector retains 83.06\% of the baseline performance under a 90\% pruning ratio.
\end{itemize}

\section{Related Work}
\subsection{3D Multi-modal Large Language Models}
In the field of 3D scene understanding, existing studies have explored 3D MLLMs for point cloud object understanding~\cite{tang2024minigpt,qi2024shapellm,xu2024pointllm,han2023imagebind,chu2025daffordancellm,huang2025zero} and scene-level comprehension~\cite{huang2024chat,hong20233d,he2024segpoint,chen2024ll3da,fu2024scene,chen2024grounded,qi2025gpt4scene,liu2024survey,huang2023dense,huang2024advancing,yu2025inst3d,wang2025data,yeshwanth2025excap3d,liu2026direction,jiang2026proxy3d,qi2025gpt4scene,chen2025vid}. Meanwhile, such as Chat-3D~\cite{huang2023chat}, Chat-Scene~\cite{huang2024chat}, 3DGraphLLM~\cite{zemskova20243dgraphllm}, LLaVA³~\cite{petit2026llava3}, and Chat-Scene++~\cite{huang2026chat}, further adopted object-centric modeling paradigms to capture fine-grained spatial semantic relationships.


\subsection{Training-free Visual Token Pruning}
Training-free methods reduce computational overhead by pruning, sampling, or merging visual tokens without parameter updates, such as adaptive token sampling~\cite{fayyaz2022adaptive}, zero-shot token pruning~\cite{wang2024zero}, token merging~\cite{bolya2022tome}, and plug-and-play token merging and splitting~\cite{ju2024turbo}. Recently, training-free visual token compression has attracted attention in MLLMs, as these methods can be applied to pre-trained models without fine-tuning the base model or training additional compression modules. Existing training-free MLLM acceleration methods usually select, merge, or remove redundant visual tokens based on attention scores~\cite{shang2024llava,chen2025image,zhao2024stitch,wang2024cls,ye2024fit,xu2025visiondrop,li2026aot,li2026transprune}, token similarity~\cite{shang2024llava,zhong2024aim,jiang2025kind}, text guidance~\cite{zhang2024sparsevlm,yu2026visiontrim}, graph structures~\cite{jiang2025kind,zhang2026d2pruner}, or layer-wise token statistics~\cite{chen2025image,ye2024fit,lin2024boosting}. However, these methods fail to explicitly preserve object-level semantics and spatial structures in 3D scenes, which may remove task-relevant objects or relational context.


\begin{figure}[t]
    \centering
    \includegraphics[width=\linewidth]{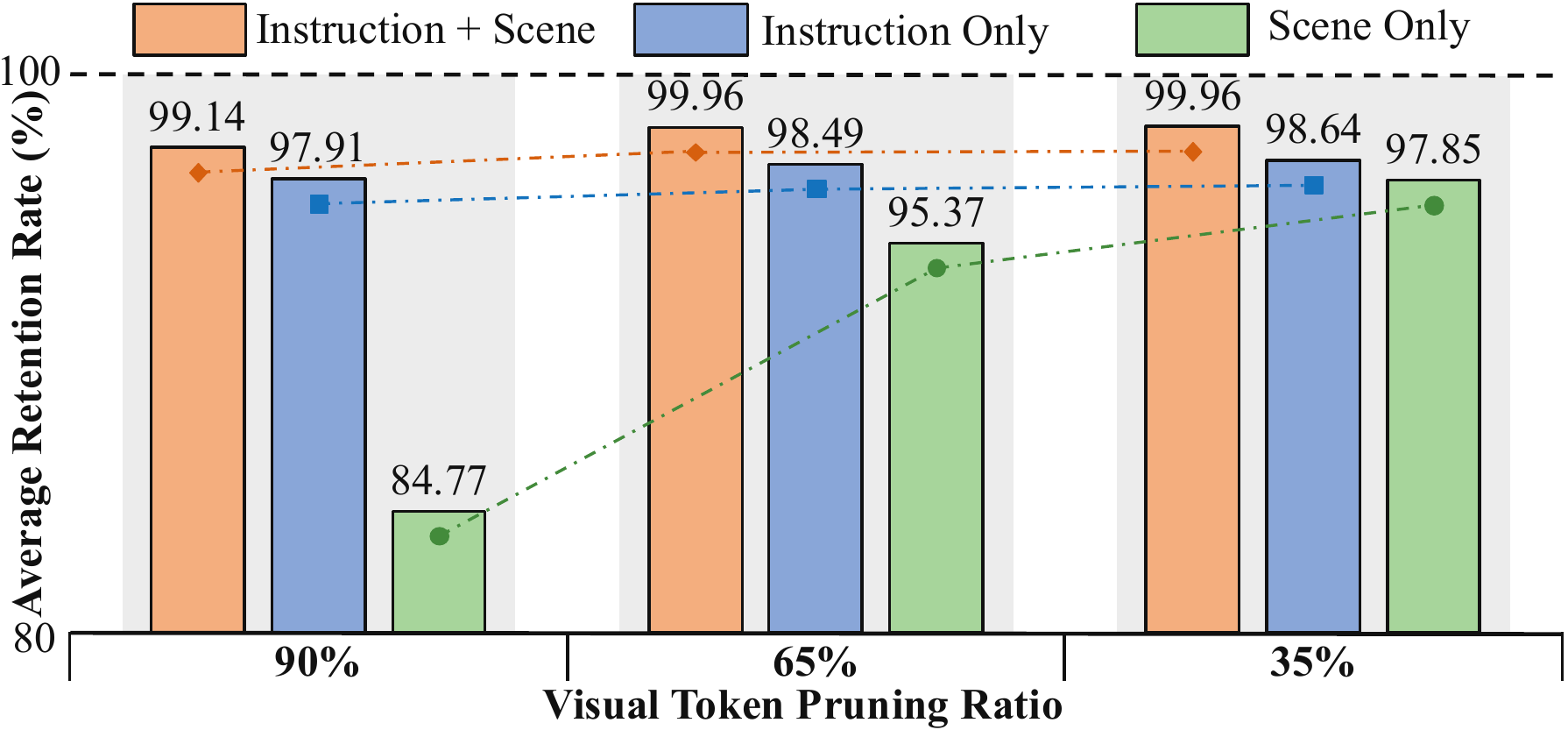}
    \caption{Average performance retention under different pruning ratios on Vicuna-7B-v1.5. Instruction Only and Scene Only use pre-extracted instruction-to-visual and visual-to-visual attention scores from LLM, respectively.}
    \label{fig:mov_full_compare}
\end{figure}

\begin{figure}[t]
    \centering
    \includegraphics[width=\linewidth]{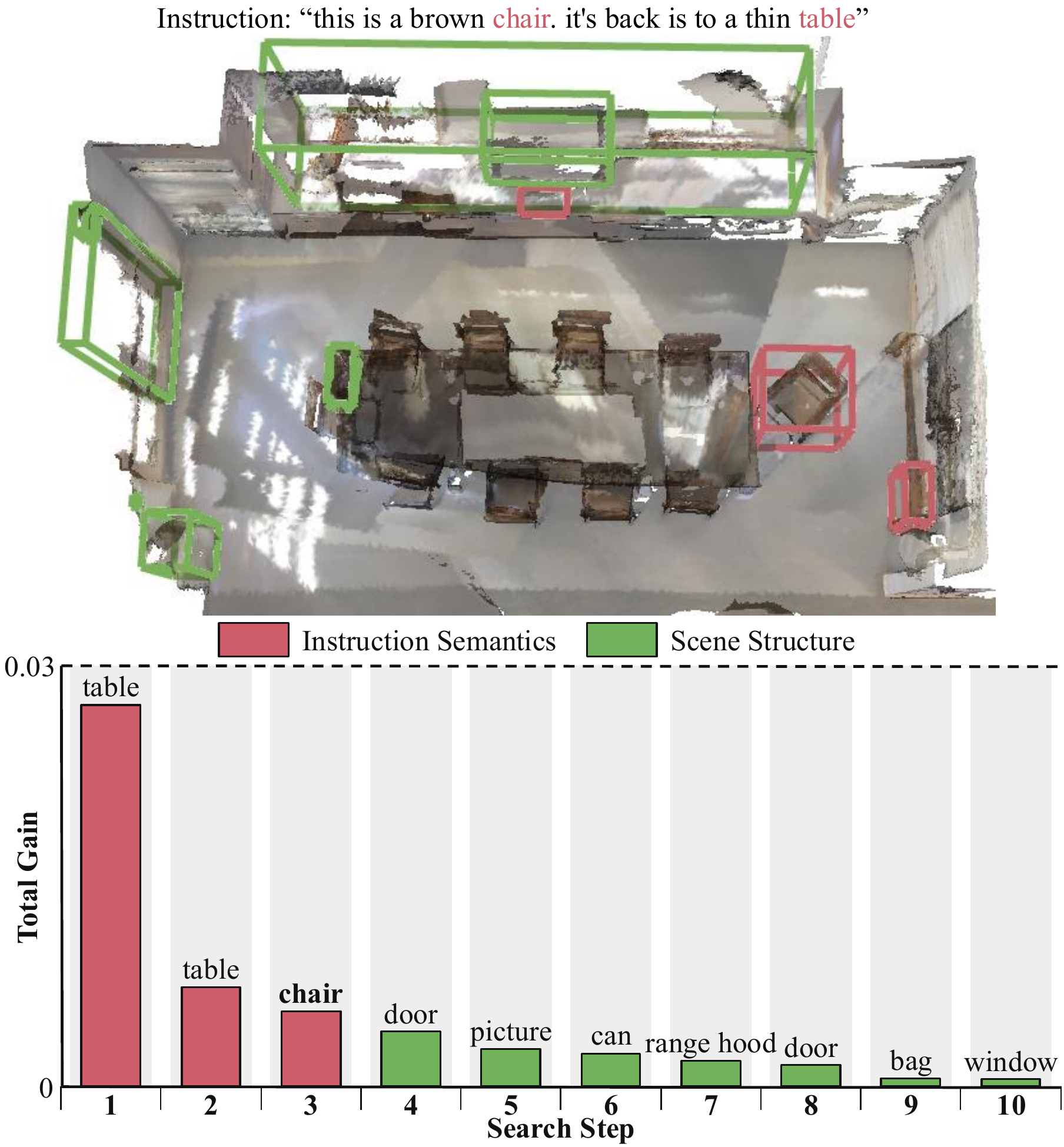}
    \caption{
    Visualization of the adaptive greedy search process in CoSelector.
    In the upper panel, objects primarily favored by instruction semantics are highlighted in \textcolor{instructionred}{red}, while those primarily favored by scene structure are highlighted in \textcolor{scenegreen}{green}.
    The lower panel shows the object selected at each search step according to the highest adaptive selection score.
    }
    \label{fig:mov_fig}
\end{figure}

\begin{figure*}[t]
    \centering
    \includegraphics[width=\linewidth]{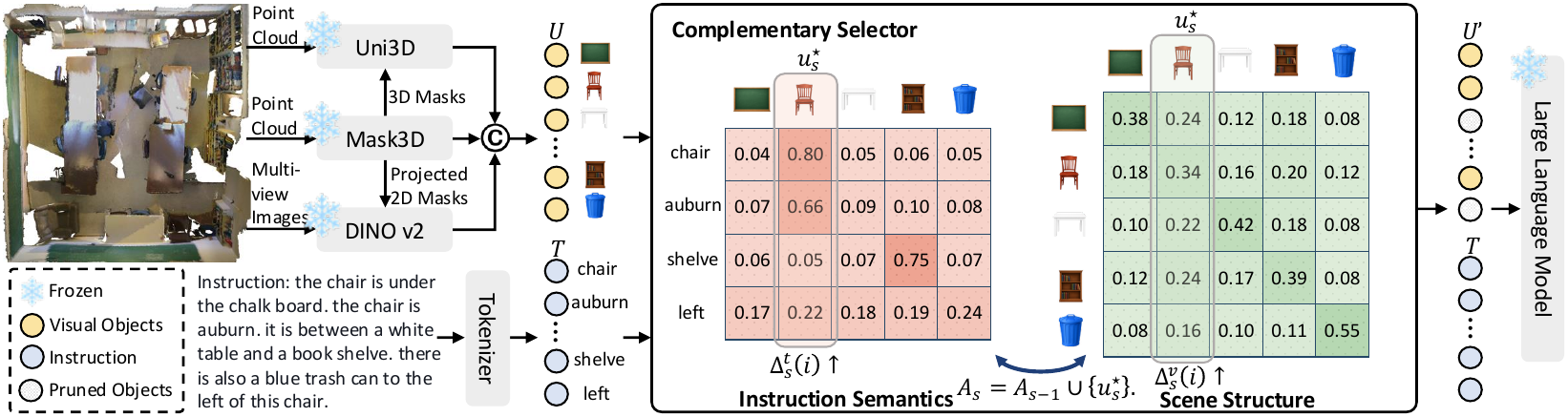}
    \caption{Overview of our proposed CoSelector. CoSelector adaptively selects objects under joint instruction-semantic and scene-structural guidance, then feeds them together with instruction tokens into the LLM for efficient inference.}
    \label{fig:method_pipeline}
\end{figure*}

\section{Method}

\subsection{Motivated Insights}

In scene-level 3D MLLM question answering, instruction semantics and scene structure provide complementary information. Instruction semantics identifies task-relevant targets and attributes, while scene structure preserves spatial references, relational context, and scene layouts. Jointly modeling both avoids retaining the target without necessary context or preserving scene structure while missing the queried object. As shown in Fig.~\ref{fig:mov_full_compare}, we pre-extract instruction-to-visual and visual-to-visual attention scores from LLM inference as pruning guidance (See Section A of the supplementary material). At a 90\% pruning ratio, jointly using instruction semantics and scene structure improves performance retention by 1.23\% and 14.37\% over instruction-only and scene-only guidance, respectively. Similar advantages are observed at 65\% and 35\% pruning. We attribute this improvement to the complementarity of the two signals, which preserve task-relevant targets and necessary spatial references, consistently achieving the highest retention across pruning ratios.

Based on the above observation, visual token selection should prioritize objects that collectively preserve both instruction semantics and scene structure. Therefore, we propose a Complementary Selector (CoSelector), which progressively selects complementary visual tokens according to their instruction-semantic and scene-structural marginal gains, while dynamically balancing the two signals based on their discriminability and magnitude. As shown in Fig.~3, the upper panel illustrates that the selected objects include those primarily favored by instruction semantics and those primarily favored by scene structure. The lower panel of Fig.~3 presents the corresponding search order. CoSelector first retains objects explicitly mentioned in or highly relevant to the instruction, such as the chair and tables, to identify the target. CoSelector then selects scene-structural objects, such as the picture, doors, and trash can, to complement the overall scene layout and relational context.

\subsection{Inference Overview}
Since semantic entities and their spatial relations in 3D scenes are naturally organized at the object level, independently pruning individual visual tokens may disrupt the integrity of object features. Therefore, following Chat-Scene ~\cite{huang2024chat}, we aggregate visual tokens into object-level features. 
Specifically, as shown in the left part of Fig.~\ref{fig:method_pipeline}, given a 3D scene $\mathcal{P} \in \mathbb{R}^{N_p \times c}$, Mask3D first generates $N$ object instance masks $\mathcal{M} \in \{0,1\}^{N \times N_p}$, where $N_p$ denotes the number of points in the scene and $c$ denotes the dimension of the point-wise input features.
Uni3D~\cite{zhou2024uni3d} then encodes $\mathcal{P}$ and aggregates 3D object features $F^{3D}=\left[f_1^{3D},\ldots,f_N^{3D}\right]\in\mathbb{R}^{N\times d}$ based on object instance masks $\mathcal{M}$, where $d$ denotes the dimension of the object features.
Meanwhile, $\mathcal{P}$ is projected onto the multi-view images under the guidance of $\mathcal{M}$ to identify the corresponding 2D object regions, from which DINOv2~\cite{oquab2023dinov2} extracts and aggregates the 2D object feature $F^{2D}=\left[f_1^{2D},\ldots,f_N^{2D}\right]\in\mathbb{R}^{N\times d}$.
Then, each object is assigned a unique learnable identifier embedding $f_i^{\mathrm{id}} \in \mathbb{R}^{d}$, which is randomly initialized and optimized during the training of the base 3D MLLM, yielding $F^{\mathrm{id}}=\left[f_1^{\mathrm{id}},\ldots,f_N^{\mathrm{id}}\right]\in\mathbb{R}^{N\times d}$.
After that, $F^{3D}$, $F^{2D}$, and $F^{id}$ are concatenated to obtain the final object-level feature $F \in\mathbb{R}^{3N\times d}$. 
The resulting feature $F$ is mapped into the LLM embedding space through a linear projection, yielding the projected object feature $U \in\mathbb{R}^{3N\times d'}$.


To reduce LLM inference overhead, we perform object selection before feeding the visual features into the LLM. Specifically, the object features $U$ and the instruction features $T \in\mathbb{R}^{L\times d'}$, where $L$ denotes the instruction length, are fed into CoSelector. CoSelector jointly considers instruction semantics and scene structure to select objects. The retained object features $U'\in\mathbb{R}^{3K\times d'}$ are then concatenated with the instruction features $T$ and fed into the LLM for response generation, where $K$ denotes the number of retained objects.

\begin{table*}[t]
\centering
\footnotesize

\setlength{\tabcolsep}{1.8pt}

\begin{tabular}{l|
                cc
                cc
                cc
                cc
                cc
                |c}
\toprule
& \multicolumn{2}{c}{\textbf{ScanRefer}} 
& \multicolumn{2}{c}{\textbf{Multi3DRefer}}
& \multicolumn{2}{c}{\textbf{Scan2Cap}}
& \multicolumn{2}{c}{\textbf{ScanQA}}
& \multicolumn{2}{c|}{\textbf{SQA3D}}
& \\

\cmidrule(lr){2-3}
\cmidrule(lr){4-5}
\cmidrule(lr){6-7}
\cmidrule(lr){8-9}
\cmidrule(lr){10-11}

\textbf{Method} 
& Acc@0.25 & Acc@0.5
& F1@0.25 & F1@0.5
& C@0.5 & B-4@0.5
& C & B-4
& EM & EM-R
& \textbf{AVG} \\
\midrule

\multicolumn{12}{c}{\textbf{\textit{Model Without Visual Token Pruning}}} \\
\midrule

Chat-Scene~\cite{huang2024chat} &
56.21 & 50.42 &
58.14 & 53.24 &
76.35 & 35.86 &
84.23 & 13.57 &
53.98 & 56.80 &
100.00\% \\

\midrule
\multicolumn{12}{c}{\textbf{\textit{Model Under 35\% Visual Token Pruning}}} \\
\midrule

FastV$_{\text{ECCV 2024}}$~\cite{chen2025image} &
55.40 & 49.86 &
57.39 & 52.69 &
75.94 & \textbf{35.89} &
84.49 & 12.90 &
\textbf{54.22} & \textbf{56.77} &
99.04\% \\

SparseVLM$_{\text{ICML 2025}}$~\cite{zhang2024sparsevlm} &
56.16 & 50.56 &
58.18 & 53.40 &
39.83 & 28.83 &
80.17 & 12.24 &
51.41 & 53.86 &
90.85\% \\

D$^2$Pruner$_{\text{AAAI 2026}}$~\cite{zhang2026d2pruner} &
55.33 & 49.81 &
44.49 & 40.16 &
30.02 & 27.30 &
82.36 & 13.23 &
51.72 & 54.20 &
85.11\% \\

TransPrune$_{\text{CVPR 2026}}$~\cite{li2026transprune} &
\textbf{56.36} & \textbf{50.72} &
58.21 & 53.39 &
26.88 & 26.28 &
67.41 & 10.50 &
47.24 & 49.57 &
84.19\% \\

\rowcolor{gray!15}
\textbf{CoSelector (Ours)} &
55.87 & 50.31 &
\textbf{58.42} & \textbf{53.57} &
\textbf{77.23} & 35.83 &
\textbf{88.11} & \textbf{14.06} &
53.52 & 56.13 &
\textbf{100.75\%} \\

\midrule
\multicolumn{12}{c}{\textbf{\textit{Model Under 65\% Visual Token Pruning}}} \\
\midrule

FastV$_{\text{ECCV 2024}}$~\cite{chen2025image} &
29.13 & 26.55 &
33.61 & 31.44 &
47.42 & 30.60 &
84.96 & 13.40 &
53.27 & \textbf{55.91} &
76.55\% \\

SparseVLM$_{\text{ICML 2025}}$~\cite{zhang2024sparsevlm} &
40.32 & 36.00 &
37.42 & 34.11 &
34.25 & 28.09 &
76.70 & 11.57 &
50.67 & 53.19 &
75.86\% \\

D$^2$Pruner$_{\text{AAAI 2026}}$~\cite{zhang2026d2pruner} &
29.33 & 23.90 &
27.27 & 24.18 &
28.53 & 26.82 &
80.22 & 12.89 &
51.59 & 54.11 &
68.51\% \\

TransPrune$_{\text{CVPR 2026}}$~\cite{li2026transprune} &
39.87 & 35.59 &
37.36 & 34.04 &
24.94 & 25.87 &
66.79 & 9.86 &
47.18 & 49.57 &
70.11\% \\

\rowcolor{gray!15}
\textbf{CoSelector (Ours)} &
\textbf{52.02} & \textbf{46.23} &
\textbf{54.77} & \textbf{49.77} &
\textbf{73.58} & \textbf{35.17} &
\textbf{88.44} & \textbf{14.68} &
\textbf{53.28} & 55.88 &
\textbf{97.66\%} \\

\midrule
\multicolumn{12}{c}{\textbf{\textit{Model Under 90\% Visual Token Pruning}}} \\
\midrule

FastV$_{\text{ECCV 2024}}$~\cite{chen2025image} &
3.92 & 3.23 &
9.20 & 8.91 &
18.65 & 21.88 &
65.28 & 10.31 &
48.16 & 50.76 &
46.34\% \\

SparseVLM$_{\text{ICML 2025}}$~\cite{zhang2024sparsevlm} &
11.97 & 9.48 &
15.74 & 14.33 &
23.84 & 25.72 &
67.79 & 10.41 &
48.56 & 50.92 &
53.38\% \\

D$^2$Pruner$_{\text{AAAI 2026}}$~\cite{zhang2026d2pruner} &
10.43 & 7.61 &
13.89 & 12.48 &
25.07 & 25.72 &
76.57 & 12.32 &
49.57 & 52.14 &
55.09\% \\

TransPrune$_{\text{CVPR 2026}}$~\cite{li2026transprune} &
11.87 & 9.75 &
16.00 & 14.86 &
21.34 & 24.31 &
66.67 & 9.27 &
46.63 & 48.90 &
51.16\% \\

\rowcolor{gray!15}
\textbf{CoSelector (Ours)} &
\textbf{36.34} & \textbf{31.55} &
\textbf{39.27} & \textbf{34.93} &
\textbf{67.72} & \textbf{34.04} &
\textbf{81.57} & \textbf{13.54} &
\textbf{51.35} & \textbf{53.89} &
\textbf{83.06\%} \\

\bottomrule
\end{tabular}

\caption{Performance comparison of visual token pruning methods on five 3D benchmarks based on Vicuna-7B-v1.5. AVG denotes the mean performance retention across all ten metrics relative to the unpruned baseline.}
\label{tab:3d_benchmarks}
\end{table*}
\subsection{Complementary Selector }
To address the limitations of instruction-only selection, which may overlook spatial references and contextual objects, and scene-only selection, which may discard task-relevant targets, we propose a Complementary Selector (CoSelector). Specifically, given the projected object features $U=\left[u_1,\ldots,u_N\right]$ and instruction token embeddings $T=\left[t_1,\ldots,t_L\right]$, CoSelector jointly models instruction-object semantic similarity and object-object structural similarity, and greedily selects objects according to their semantic relevance and structural importance.


\noindent \textbf{Instruction Semantics Estimation.} To model the instruction semantics, CoSelector computes the instruction–object semantic similarity between each instruction token $t_l$ and object feature $u_i$ and normalizes it over objects, yielding the instruction-object semantic matrix $P=[P_{l,i}]_{l=1,i=1}^{L,N}\in\mathbb{R}^{L\times N}$. Specifically, $P_{l,i}$ denotes semantic relevance between $l$-th instruction token $t_l$ and $i$-th object $u_i$, defined as:
\begin{equation}
P_{l,i}
=
\frac{
\exp\left(\operatorname{sim}(t_l,u_i)/\tau_t\right)
}{
\sum_{j=1}^{N}
\exp\left(\operatorname{sim}(t_l,u_j)/\tau_t\right)
},
\end{equation}
where $\operatorname{sim}(\cdot,\cdot)$ denotes cosine similarity, and $\tau_t$ is temperature parameter. Further validated in Supplementary Sec.~E.


\noindent \textbf{Scene Structure Estimation.} For 3D scene question answering, spatial reference objects, layout relations, and scene context are essential for understanding object locations and their interactions, particularly for questions involving directions, distances, and supporting relations. Therefore, CoSelector further models the scene structural relationships among objects and normalizes the object–object structural similarity over all objects, yielding the object-object structural matrix $Q=[Q_{r,i}]_{r=1,i=1}^{N,N}\in\mathbb{R}^{N\times N}$. Specifically, $Q_{r,i}$ denotes the scene structural relevance between the $r$-th object $u_r$ and the $i$-th object $u_i$, defined as:
\begin{equation}
Q_{r,i}
=
\frac{
\exp\left(\operatorname{sim}(u_r,u_i)/\tau_v\right)
}{
\sum_{j=1}^{N}
\exp\left(\operatorname{sim}(u_r,u_j)/\tau_v\right)
},
\end{equation}
where $\operatorname{sim}(\cdot,\cdot)$ denotes cosine similarity, and $\tau_v$ is temperature parameter. Further validated in Supplementary Sec.~E.


\noindent \textbf{Adaptive Object Selection.}
After obtaining the instruction-object semantic matrix $P$ and the object-object structural matrix $Q$, CoSelector progressively selects object features through an adaptive greedy search. Let $A_{s-1}$ denote the set of object features selected before the $s$-th selection step. The remaining candidate set is then given by $C_s=U\setminus A_{s-1}$.
For each candidate object $u_i\in C_s$, CoSelector initially computes its instruction semantic marginal gain $\Delta_s^t(i)$ and scene structural marginal gain $\Delta_s^v(i)$ as:
\begin{equation}
\Delta_s^t(i)
=
\sum_{l=1}^{L}
\max\left(
P_{l,i}
-
\max_{u_j\in A_{s-1}}P_{l,j},
0
\right),
\end{equation}

\begin{equation}
\Delta_s^v(i)
=
\sum_{r=1}^{N}
\max\left(
Q_{r,i}
-
\max_{u_j\in A_{s-1}}Q_{r,j},
0
\right).
\end{equation}

Then, CoSelector normalizes the instruction semantic marginal gains $\Delta_s^t$ and scene structural marginal gains $\Delta_s^v$ over the candidate set $C_s$, yielding the corresponding probability distributions $p_i^t$ and $p_i^v$, respectively.
After that, CoSelector computes the entropy of $p_i^t$ and $p_i^v$, respectively, obtaining the corresponding selection confidences $C(\Delta_s^t)$ and $C(\Delta_s^v)$, which quantify their ability to distinguish candidate objects in the current candidate set $C_s$:

\begin{equation}
C(\Delta_s^t)
=
1-
\frac{
-\sum_{u_i\in C_s}p_i^t\log p_i^t
}{
\log |C_s|
},
\end{equation}

\begin{equation}
C(\Delta_s^v)
=
1-
\frac{
-\sum_{u_i\in C_s}p_i^v\log p_i^v
}{
\log |C_s|
}.
\end{equation}

\begin{figure*}[t]
    \centering
    \includegraphics[width=\linewidth]{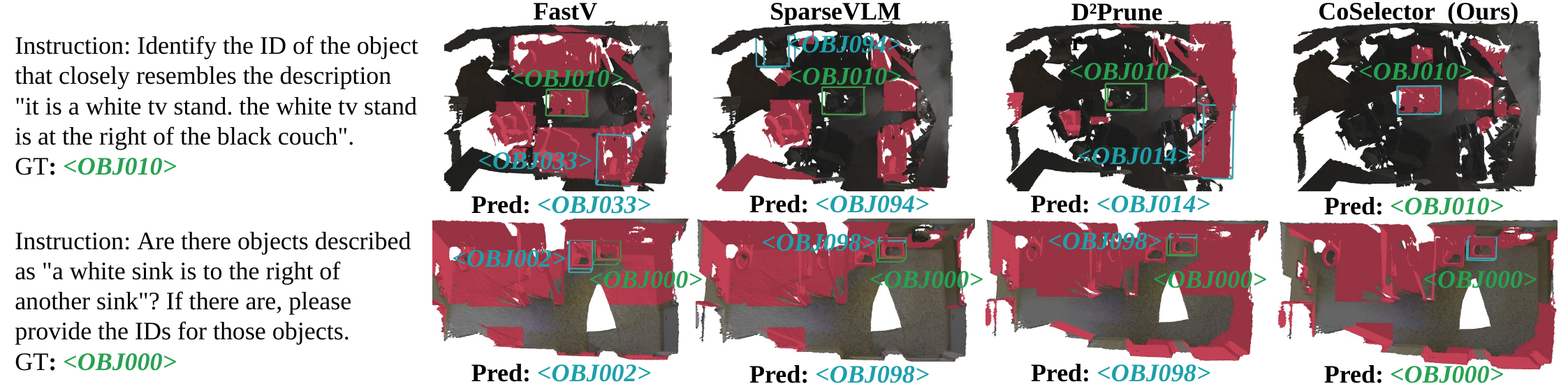}
    \caption{Qualitative comparison of visual token pruning methods at a 90\% pruning ratio using Vicuna-7B-v1.5.}
    \label{fig:example_upload}
\end{figure*}

When the gain distribution of either instruction semantics $\Delta_s^t$ or scene structure $\Delta_s^v$ is more concentrated, a small number of candidate objects receive substantially higher gains, indicating stronger discriminability and a higher selection confidence $C(\Delta_s^t)$ or $C(\Delta_s^v)$. Conversely, a nearly uniform gain distribution indicates limited discriminability and lower selection confidence.

To measure the reliability of scene structure relative to instruction semantics in distinguishing candidate objects, CoSelector computes its confidence proportion. When the target object in a scene must be distinguished through spatial positions, reference relations, or scene layout, scene structure provides clearer selection cues, resulting in a larger $\rho_s$. Conversely, when the target can be directly identified from its category or attributes in the instruction and scene structure provides limited additional discrimination, $\rho_s$ decreases:
\begin{equation}
\rho_s
=
\frac{
C(\Delta_s^v)
}{
C(\Delta_s^t)+C(\Delta_s^v)+\epsilon
},
\end{equation}
where $\epsilon$ is a small positive constant for numerical stability.

Since $\rho_s$ only reflects the relative reliability of scene structure in distinguishing candidate objects but does not capture the magnitude of the structural information, a concentrated distribution may still produce a high $\rho_s$ even when the structural gains are small. Therefore, CoSelector introduces $\mu_s$ to measure the relative magnitude of structural marginal gains:
\begin{equation}
\mu_s
=
\frac{
\sum_{u_i\in C_s}\Delta_s^v(i)
}{
\sum_{u_i\in C_s}\Delta_s^t(i)
+
\sum_{u_i\in C_s}\Delta_s^v(i)
+
\epsilon
}.
\end{equation}

Finally, the adaptive structural weight $\lambda_s$ and the combined selection score of each candidate object are defined as:
\begin{equation}
\lambda_s=\rho_s\mu_s,
\qquad
G_s(i)=\Delta_s^t(i)+\lambda_s\Delta_s^v(i).
\end{equation}

When scene structure is more reliable and contributes larger marginal gains, $\lambda_s$ increases, encouraging CoSelector to retain structurally important objects. Otherwise, $\lambda_s$ decreases, directing selection toward objects relevant to the instruction.
CoSelector then selects the candidate object feature with the highest combined score:
\begin{equation}
u_s^{\star}
=
\arg\max_{u_i\in C_s}G_s(i),
\qquad
A_s
=
A_{s-1}\cup\{u_s^{\star}\}.
\end{equation}

This process is repeated until top-$K$ object features $U'$ are selected. CoSelector dynamically updates candidate importance based on the selected objects, reducing instruction semantic and scene structural redundancy while preserving objects refer to instruction semantics and scene structure.

\begin{table}[t]
\centering

\small

\setlength{\tabcolsep}{2.8pt}
\renewcommand{\arraystretch}{1.08}

\begin{tabular}{l|ccc|c}
\toprule
\textbf{Method}
& \textbf{ScanRefer}
& \textbf{Scan2Cap}
& \textbf{SQA3D}
& \textbf{AVG$_3$} \\
\midrule

\multicolumn{5}{c}{\textit{\textbf{Llama3-8B-Instruct}}} \\
\midrule

Llama3-8B-Instruct
& 52.83
& 37.71
& 58.92
& 100.00\% \\

FastV
& 8.21
& 24.60
& 52.12
& 56.41\% \\

SparseVLM
& 7.84
& 26.72
& 53.08
& 58.59\% \\

TransPrune
& 8.14
& 24.35
& 53.45
& 56.90\% \\

D$^2$Pruner
& 7.72
& 24.54
& 52.85
& 56.46\% \\

\rowcolor{gray!15}
\textbf{CoSelector (Ours)}
& \textbf{37.72}
& \textbf{36.41}
& \textbf{56.53}
& \textbf{87.97\%} \\

\midrule
\multicolumn{5}{c}{\textit{\textbf{Qwen2-7B-Instruct}}} \\
\midrule

Qwen2-7B-Instruct
& 51.70
& 36.01
& 57.90
& 100.00\% \\

FastV
& 9.97
& 22.58
& 52.02
& 57.28\% \\

SparseVLM
& 7.28
& 21.67
& 51.13
& 54.19\% \\

TransPrune
& 7.64
& 22.10
& 51.13
& 54.82\% \\

D$^2$Pruner
& 7.23
& 22.18
& 51.07
& 54.59\% \\

\rowcolor{gray!15}
\textbf{CoSelector (Ours)}
& \textbf{37.77}
& \textbf{24.78}
& \textbf{54.81}
& \textbf{78.84\%} \\

\midrule
\multicolumn{5}{c}{\textit{\textbf{Qwen3-8B-Instruct}}} \\
\midrule

Qwen3-8B-Instruct
& 51.86
& 37.58
& 58.46
& 100.00\% \\

FastV
& 6.18
& 26.72
& 50.14
& 56.26\% \\

SparseVLM
& 6.05
& 26.37
& 50.23
& 55.92\% \\

TransPrune
& 6.08
& 26.36
& 50.29
& 55.96\% \\

D$^2$Pruner
& 6.70
& 26.09
& 50.84
& 56.44\% \\

\rowcolor{gray!15}
\textbf{CoSelector (Ours)}
& \textbf{32.89}
& \textbf{28.88}
& \textbf{54.74}
& \textbf{77.97\%} \\

\bottomrule
\end{tabular}
\caption{
Performance comparison under a 90\% visual token pruning ratio across three LLM backbones. 
}
\label{tab:compact_pruning_comparison}
\end{table}

\begin{table}[t]
\centering
\small

\setlength{\tabcolsep}{2.8pt}
\renewcommand{\arraystretch}{1.08}

\begin{tabular}{cc|ccc|c}
\toprule
\textbf{Instruction}
& \textbf{Scene}
& \textbf{ScanRefer}
& \textbf{Scan2Cap}
& \textbf{SQA3D}
& \textbf{AVG$_3$} \\
\midrule

$\checkmark$
&
& 24.40
& 32.96
& 52.45
& 77.55\% \\

&
$\checkmark$
& 12.52
& 26.21
& 52.27
& 63.32\% \\

\rowcolor{gray!15}
$\boldsymbol{\checkmark}$
& $\boldsymbol{\checkmark}$
& \textbf{31.55}
& \textbf{34.04}
& \textbf{53.89}
& \textbf{84.13\%} \\

\bottomrule
\end{tabular}

\caption{
Ablation of instruction and scene guidance under 90\% visual token pruning based on Vicuna-7B-v1.5. 
}
\label{tab:instruction_scene_ablation_90}
\end{table}

\begin{table}[t]
\centering
\small

\setlength{\tabcolsep}{2.8pt}
\renewcommand{\arraystretch}{1.08}

\begin{tabular}{c|ccc|c}
\toprule
\textbf{Weight $\lambda_s$}
& \textbf{ScanRefer}
& \textbf{Scan2Cap}
& \textbf{SQA3D}
& \textbf{AVG$_3$} \\
\midrule

0.5
& 24.40
& 32.96
& 53.22
& 78.00\% \\

$\rho_s$
& 24.58
& 33.26
& 52.91
& 78.22\% \\

$\mu_s$
& 23.70
& 32.67
& 52.21
& 76.68\% \\

\rowcolor{gray!15}
$\rho_s\mu_s$
& \textbf{31.55}
& \textbf{34.04}
& \textbf{53.89}
& \textbf{84.13\%} \\

\bottomrule
\end{tabular}

\caption{
Adaptive-weight ablation under 90\% visual token pruning based on Vicuna-7B-v1.5.
}
\label{tab:adaptive_weight_ablation_90}
\end{table}

\section{Experiments}
\subsection{Experiment Settings}
\noindent
\textbf{Implementations Details.} 
We adopt Chat-Scene~\cite{huang2024chat} as the baseline and train and evaluate on two NVIDIA A800 GPUs using Python 3.9.17, PyTorch 2.5.1, and CUDA 12.1. We fine-tune the MLLM backbones using LoRA with rank 16, scaling factor 32, and dropout 0.05, and optimize them with AdamW using a batch size of 32 and a learning rate of $5\times10^{-6}$.
During LLM inference, CoSelector is introduced under the same setup without training. To reduce random variation, each experiment is conducted twice, and the average result is reported. Due to space limitations, we report Acc@0.5, B-4@0.5, and EM-R for ScanRefer, Scan2Cap, and SQA3D, respectively. Full results and efficiency analysis are provided in the supplementary material.

\noindent 
\textbf{Datasets and Metrics.} 
We evaluate our approach on five 3D vision-language benchmarks,
ScanRefer~\cite{chen2020scanrefer} for single-object grounding,
Multi3DRefer~\cite{zhang2023multi3drefer} for multi-object grounding,
Scan2Cap~\cite{chen2021scan2cap} for dense captioning,
and both ScanQA~\cite{azuma2022scanqa} and SQA3D~\cite{ma2022sqa3d} for visual question answering.
For ScanRefer~\cite{chen2020scanrefer}, we report Acc@0.25 and Acc@0.5, considering predictions correct if their IoU with ground truth exceeds the threshold.
Multi3DRefer~\cite{zhang2023multi3drefer} is evaluated using F1 scores at IoU thresholds of 0.25 and 0.5.
For Scan2Cap~\cite{chen2021scan2cap}, we adopt CIDEr@0.5 and BLEU-4@0.5, which couple captioning metrics with IoU-based localization.
ScanQA~\cite{azuma2022scanqa} uses CIDEr~\cite{vedantam2015cider} and BLEU-4~\cite{papineni2002bleu}, while SQA3D~\cite{ma2022sqa3d} uses EM and EM-R~\cite{huang2023embodied}. 

\begin{figure}[t]
    \centering
    \includegraphics[width=\linewidth]{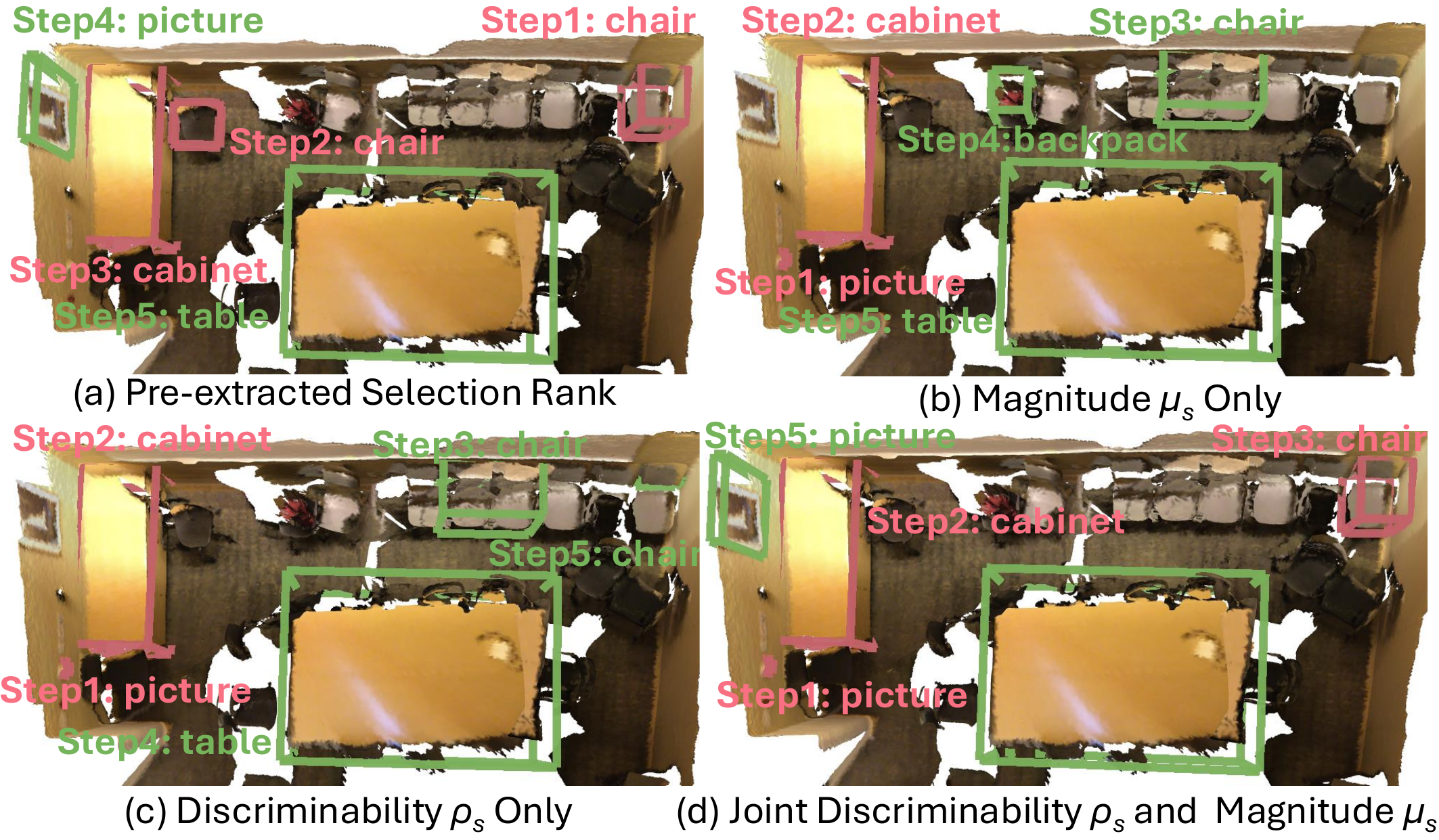}
    \caption{Ablation Study of $\lambda_s$. (a) Pre-extracted attention ranks. (b) $\mu_s$ favors large marginal gains but may retain strongly activated yet ambiguous objects. (c) $\rho_s$ favors discriminative candidates but may overestimate weak, concentrated signals. (d) Combining both selects strong and discriminative signals while suppressing ambiguous objects.
}
    \label{fig:example_pu}
\end{figure}

\subsection{Compare With State-of-the-Art}
As shown in Table.~\ref{tab:3d_benchmarks}, CoSelector achieves the best average performance across different pruning ratios and retains 83.06\% of the baseline performance under 90\% pruning, outperforming the strongest competing method by 27.97\%. We attribute this improvement to the joint modeling of instruction semantics and scene structure. Fig.~\ref{fig:example_upload} further shows that CoSelector retains instruction-relevant objects and their spatial references, whereas existing methods may remove critical objects and produce incorrect predictions.
Notably, under a 35\% pruning ratio, CoSelector achieves a performance retention rate of 100.75\%, slightly surpassing the unpruned baseline, possibly because it removes some redundant or distracting objects.
In addition, Table~\ref{tab:compact_pruning_comparison} shows that CoSelector retains 87.97\%, 78.84\%, and 77.97\% of the baseline performance on Llama3-8B-Instruct, Qwen2-7B-Instruct, and Qwen3-8B-Instruct, respectively, outperforming the strongest competing methods by 29.38\%, 21.56\%, and 21.53\%. 

\subsection{Ablation Studies}

\noindent \textbf{Effectiveness of the CoSelector Strategy.}
As shown in Table~\ref{tab:instruction_scene_ablation_90}, jointly using instruction semantics and scene structure achieves an average performance retention of 84.13\% across the three reported metrics, outperforming instruction-only and scene-only guidance by 6.58\% and 20.81\%, respectively. This improvement demonstrates their complementarity, instruction semantics preserves task-relevant targets, while scene structure provides additional spatial references.

\noindent \textbf{Ablation Study of the Adaptive Weight $\lambda_s$.}
As shown in Table~\ref{tab:adaptive_weight_ablation_90}, combining $\rho_s$ and $\mu_s$ achieves an average performance retention of 84.13\%, outperforming the fixed-weight, $\rho_s$-only, and $\mu_s$-only settings by 6.13\%, 5.91\%, and 7.45\%, respectively. As further illustrated in Fig.~\ref{fig:example_pu}, using only $\rho_s$ may overemphasize weak yet highly concentrated signals, while using only $\mu_s$ may retain strongly activated but ambiguous objects. Combining $\rho_s$ and $\mu_s$ favors signals that are both strong and discriminative, thereby suppressing unreliable selections. Further discussion and examples of the complementarity between $\rho_s$ and $\mu_s$ are provided in Section B of the supplementary material.

\noindent \textbf{Ablation Study of Different Input Visual Tokens.}
As shown in Table~\ref{tab:token_level_ablation_90}, jointly retaining all three types of visual tokens achieves an average performance retention of 84.13\%, exceeding the strongest single-token setting, $F^{2D}$, by 26.37\%. Object identifier embeddings distinguish individual instances, 3D features encode geometric and spatial information, and 2D features provide color and appearance semantics. Combining these complementary cues produces more complete object representations and reduces ambiguity in object recognition and spatial reasoning.

\begin{table}[t]
\centering
\small

\setlength{\tabcolsep}{2.8pt}
\renewcommand{\arraystretch}{1.08}

\begin{tabular}{c|ccc|c}
\toprule
\textbf{Embeddings}
& \textbf{ScanRefer}
& \textbf{Scan2Cap}
& \textbf{SQA3D}
& \textbf{AVG$_3$} \\
\midrule

Random
& 4.09
& 22.29
& 52.05
& 53.97\% \\

$F^{id}$
& 2.62
& 20.07
& 49.66
& 49.53\% \\

$F^{3D}$
& 2.72
& 25.08
& 49.48
& 54.15\% \\

$F^{2D}$
& 2.70
& 25.69
& 54.69
& 57.76\% \\

$F^{id} + F^{3D}$
& 2.49
& 20.29
& 49.57
& 49.60\% \\

$F^{id} + F^{2D}$
& 4.00
& 22.14
& 52.36
& 53.95\% \\

$F^{3D} + F^{2D}$
& 2.71
& 24.55
& 53.83
& 56.20\% \\

\rowcolor{gray!15}
$F^{id} + F^{2D} + F^{3D}$
& \textbf{31.55}
& \textbf{34.04}
& \textbf{53.89}
& \textbf{84.13\%} \\

\bottomrule
\end{tabular}

\caption{
Token-level pruning ablation under a 90\% visual token pruning ratio based on Vicuna-7B-v1.5. 
}
\label{tab:token_level_ablation_90}
\end{table}

\section{Conclusion}
We propose CoSelector, a training-free visual token selection method for efficient scene-level 3D MLLMs. CoSelector jointly models instruction semantics and scene structure and adaptively balances their marginal gains through greedy search, preserving task-relevant targets together with essential spatial references and relational context. Meanwhile, across five 3D vision-language benchmarks, CoSelector consistently outperforms existing training-free methods across pruning ratios and LLM backbones, retaining 83.06\% of baseline performance at 90\% pruning ratio.

\section*{Acknowledgments}
This work was supported by the National Natural Science Foundation of China (No. 62301451, 62471405, 62331003); Jiangsu Young Elite Scientists Development Program (JSTJ-2026-876); Suzhou Young Elite Scientists Development Program (SZTJ-2026-A114); Basic Research Program of Jiangsu (BK20241814).

\bibliography{aaai2027}


\end{document}